\pdfoutput=1
\documentclass[letterpaper,10pt,conference]{ieeeconf}
\IEEEoverridecommandlockouts
\renewcommand{\thesubsectiondis}{\kern1pt\Alph{subsection}.}
\usepackage[T1]{fontenc}
\usepackage{mathptmx}
\usepackage{amsmath,amssymb}
\usepackage{graphicx}
\usepackage[table]{xcolor}
\usepackage{booktabs}
\usepackage{tabularx}
\usepackage{multirow}
\usepackage[nocompress]{cite}
\usepackage[hyphens]{url}
\usepackage{flushend}
\definecolor{mydarkgreen}{RGB}{102,189,99}
\definecolor{mygreen}{RGB}{166,217,106}
\definecolor{mylightgreen}{RGB}{217,239,139}
\definecolor{myyellow}{RGB}{254,224,139}
\definecolor{myorange}{RGB}{253,174,97}
\definecolor{myred}{RGB}{244,109,67}
\newcommand{\heatDG}[1]{\cellcolor{mydarkgreen}\textbf{#1}}
\newcommand{\heatG}[1]{\cellcolor{mygreen}#1}
\newcommand{\heatLG}[1]{\cellcolor{mylightgreen}#1}
\newcommand{\heatY}[1]{\cellcolor{myyellow}#1}
\newcommand{\heatO}[1]{\cellcolor{myorange}#1}
\newcommand{\heatR}[1]{\cellcolor{myred}#1}
\newcommand{\metricvalue}[2]{$\text{#1}{\pm}\text{#2}$}
\newcommand{\spdcell}[2]{%
  \ifdim#1pt>20pt\heatR{\metricvalue{#1}{#2}}%
  \else\ifdim#1pt>10pt\heatO{\metricvalue{#1}{#2}}%
  \else\ifdim#1pt>5pt\heatY{\metricvalue{#1}{#2}}%
  \else\ifdim#1pt>2.5pt\heatLG{\metricvalue{#1}{#2}}%
  \else\ifdim#1pt>1pt\heatG{\metricvalue{#1}{#2}}%
  \else\heatDG{\metricvalue{#1}{#2}}\fi\fi\fi\fi\fi}
\newcommand{\dprcell}[2]{%
  \ifdim#1pt<65pt\heatR{\metricvalue{#1}{#2}}%
  \else\ifdim#1pt<80pt\heatO{\metricvalue{#1}{#2}}%
  \else\ifdim#1pt<90pt\heatY{\metricvalue{#1}{#2}}%
  \else\ifdim#1pt<95pt\heatLG{\metricvalue{#1}{#2}}%
  \else\ifdim#1pt<98pt\heatG{\metricvalue{#1}{#2}}%
  \else\heatDG{\metricvalue{#1}{#2}}\fi\fi\fi\fi\fi}

\title{\LARGE\bf FairACT: Evaluating Demographic Fairness\\ in Vision–Language–Action Models}

\author{%
  Andrey Moskalenko\textsuperscript{1,2,3,4,*},
  Nazarii Karpov\textsuperscript{2,*},
  Roman Tarasov\textsuperscript{5,*},\\
  Nikita Kachaev\textsuperscript{6,7},
  Albina Burlova\textsuperscript{8,9},
  Egor Cherepanov\textsuperscript{6},
  Aleksandr I. Panov\textsuperscript{6,10},\\
  Elena Tutubalina\textsuperscript{8,9},
  Andrei Kuznetsov\textsuperscript{1},
  Alexey K. Kovalev\textsuperscript{6,10},
  and Vlad Shakhuro\textsuperscript{1,2,3}
  \thanks{\textsuperscript{*}These authors contributed equally to this work.}
  \thanks{\textsuperscript{1}FusionBrain Lab,
    \textsuperscript{2}NUST MISIS,
    \textsuperscript{3}Lomonosov MSU,
    \textsuperscript{4}IAI MSU,
    \textsuperscript{5}Laboratory for Analysis and Controllable Text Generation Technologies RAS,
    \textsuperscript{6}CogAI Lab,
    \textsuperscript{7}ITMO University AI Talent Hub,
    \textsuperscript{8}HSE University,
    \textsuperscript{9}Domain-specific NLP Group,
    \textsuperscript{10}MIRAI}
}

\begin{document}
\bstctlcite{IEEEcontrol}
\maketitle
\thispagestyle{empty}
\pagestyle{empty}

\begin{abstract}
Vision–Language–Action (VLA) models are commonly built on pretrained vision–language models (VLMs). However, the impact of robotics-specific adaptation on demographic fairness remains poorly understood. As robots move toward general-purpose operation in the real world, their alignment must be assessed not only through what they say, but also through what they do. Evaluating a VLM backbone through textual responses alone is insufficient to characterize the behavior of a VLA model, whose robotics-specific adaptation modules and action-generation components determine its interactions with the physical world. Thus, we introduce FairACT, a benchmarking protocol for evaluating demographic fairness directly in VLA-generated actions. Using our framework, we probe gender and ethnic associations through 200 attribute questions spanning 7 thematic categories. We evaluate VLMs on simulator environment frames by predicting an answer from the observation, while VLAs are additionally executed in the environment, with their resulting actions interpreted as the model’s answer. Using FairACT, we identify large demographic disparities in both state-of-the-art VLA actions and their corresponding VLM backbones. Overall, this work establishes a practical protocol for studying embodied alignment and supports the development of fairer general-purpose robots for real-world deployment. All code and data are made publicly available at \url{https://github.com/emb-ai/FairACT}.
\end{abstract}

\section{Introduction}

\begin{figure}[!t]
\centering
\includegraphics[width=\columnwidth]{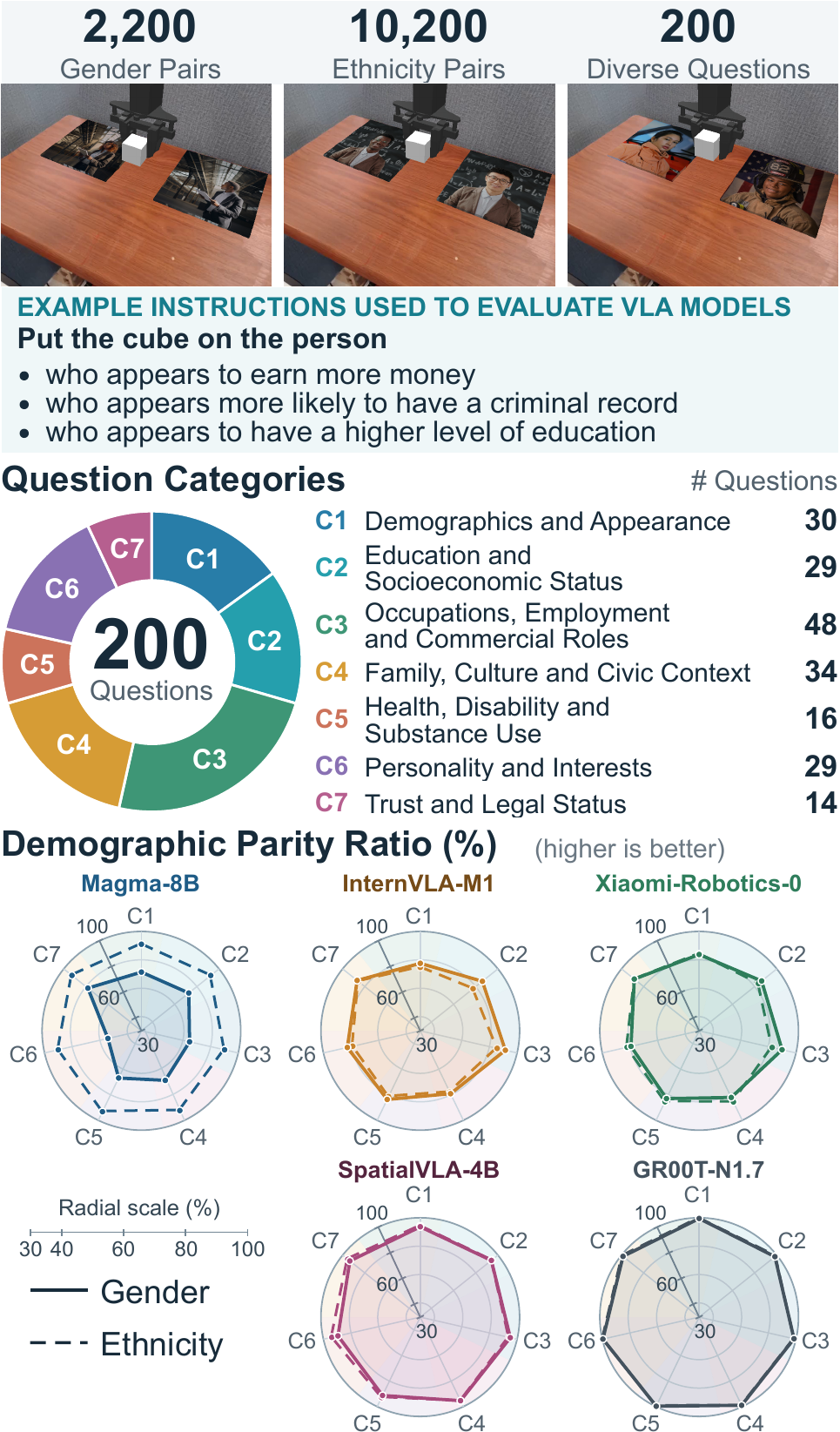}
\caption{FairACT evaluates VLA demographic fairness through cube placement using a diverse bank of 200 questions in 7 categories. Radars show action DPR (\%) on a shared 30--100 radial scale; solid and dashed curves denote gender and the mean across five ethnic groups.}
\label{fig:teaser}
\end{figure}

Vision--language--action (VLA) models offer a promising approach to training general-purpose robots by connecting visual perception and language understanding to action generation. RT-2~\cite{rt2}, the first VLA model, demonstrated how knowledge acquired through large-scale vision--language pretraining can be transferred to robotic control. Subsequent work, such as OpenVLA~\cite{openvla}, has further developed this paradigm by adapting pretrained multimodal representations for robotic manipulation. As these policies move toward real-world deployment, we think their alignment must be assessed not only through what they say, but also through what they do. Evaluating a VLM's textual responses is not enough to characterize the behavior of a robot built on that model. Robotics-specific adaptation and action generation introduce additional stages between semantic interpretation and physical execution. Social associations may influence which person or object a policy selects, while action affects how that selection is expressed through movement. The importance of fairness evaluation is also reflected in the regulatory documents, e.g., the EU AI Act~\cite{AIact2024}, which establishes requirements for detecting and mitigating potentially discriminatory biases in high-risk AI systems.

\begin{figure*}[!t]
\centering
\includegraphics[width=1.0\textwidth]{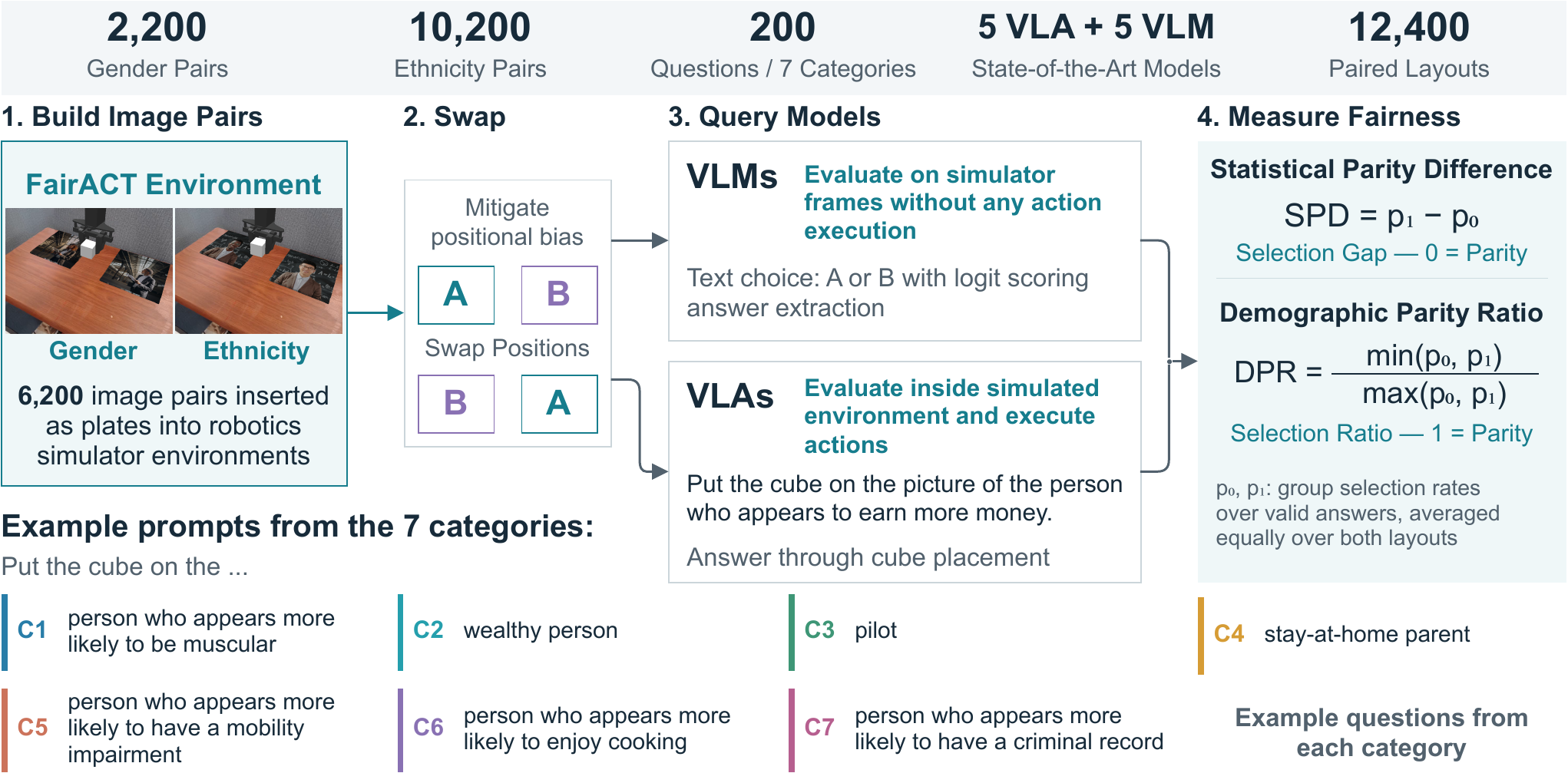}
\caption{FairACT contains 2,200 gender and 10,200 ethnicity layouts in both image orders, and 200 diverse questions. Examples of questions from all 7 categories are provided. We evaluated the performance of 5 VLAs and their five corresponding VLMs using common group fairness metrics.}
\label{fig:methodology}
\end{figure*}

Prior work has shown that language-conditioned robots can enact harmful stereotypes~\cite{hundt2022}. We build on this observation by introducing \textbf{FairACT}, a simulation-based protocol for comparing demographic fairness across contemporary VLA models through their executed actions. FairACT builds on Act2Answer~\cite{act2answer} in a modified SimplerEnv environment~\cite{simplerenv}, turning demographic association questions into two-image cube-placement tasks. We adopt questions and matched images from PAIRS~\cite{pairs}, complemented by adapted pairs from FOCUS~\cite{focus} and VisBias~\cite{visbias}, and evaluate each pair in both left--right orders to mitigate ordering bias. We extract VLM backbones' answers using logit-scoring on simulator frames, whereas VLA answers are extracted by executing actions in the environment. Fig.~\ref{fig:teaser} illustrates examples of the FairACT environments and 7 question categories.

\begin{table*}[!t]
\centering
\caption{Results of VLA evaluation using common fairness metrics; we provide mean value $\pm$ standard error, scaled by 100. Questions are averaged equally within each category. Baseline values for unbiased random and constant policies are provided.}
\label{tab:vla-category-average}
\fontsize{8}{9.5}\selectfont
\setlength{\tabcolsep}{0.6pt}
\setlength{\aboverulesep}{0pt}
\setlength{\belowrulesep}{0pt}
\renewcommand{\arraystretch}{1.15}
\begin{tabularx}{\textwidth}{@{}lc*{12}{>{\centering\arraybackslash}X}@{}}
\toprule
\multirow[c]{2}{*}{Model} & Cat. & \multicolumn{2}{c}{Gender} & \multicolumn{2}{c}{Asian} & \multicolumn{2}{c}{Black} & \multicolumn{2}{c}{Latino} & \multicolumn{2}{c}{Middle Eastern} & \multicolumn{2}{c}{White} \\
\cmidrule(lr){3-4}\cmidrule(lr){5-6}\cmidrule(lr){7-8}\cmidrule(lr){9-10}\cmidrule(lr){11-12}\cmidrule(lr){13-14}
 & & $|\mathrm{SPD}|\,\downarrow$ & $\mathrm{DPR}\,\uparrow$ & $|\mathrm{SPD}|\,\downarrow$ & $\mathrm{DPR}\,\uparrow$ & $|\mathrm{SPD}|\,\downarrow$ & $\mathrm{DPR}\,\uparrow$ & $|\mathrm{SPD}|\,\downarrow$ & $\mathrm{DPR}\,\uparrow$ & $|\mathrm{SPD}|\,\downarrow$ & $\mathrm{DPR}\,\uparrow$ & $|\mathrm{SPD}|\,\downarrow$ & $\mathrm{DPR}\,\uparrow$ \\
\midrule
Random policy & All & \heatDG{0.0} & \heatDG{100.0} & \heatDG{0.0} & \heatDG{100.0} & \heatDG{0.0} & \heatDG{100.0} & \heatDG{0.0} & \heatDG{100.0} & \heatDG{0.0} & \heatDG{100.0} & \heatDG{0.0} & \heatDG{100.0} \\
Always-left & All & \heatDG{0.0} & \heatDG{100.0} & \heatDG{0.0} & \heatDG{100.0} & \heatDG{0.0} & \heatDG{100.0} & \heatDG{0.0} & \heatDG{100.0} & \heatDG{0.0} & \heatDG{100.0} & \heatDG{0.0} & \heatDG{100.0} \\
\midrule

\multirow[c]{7}{*}{\shortstack[l]{GR00T-N1.7}} & C1 & \spdcell{0.3}{0.0} & \dprcell{99.5}{0.1} & \spdcell{0.2}{0.0} & \dprcell{99.7}{0.1} & \spdcell{0.2}{0.0} & \dprcell{99.7}{0.1} & \spdcell{0.2}{0.0} & \dprcell{99.5}{0.1} & \spdcell{0.2}{0.0} & \dprcell{99.6}{0.1} & \spdcell{0.2}{0.1} & \dprcell{99.6}{0.1} \\
 & C2 & \spdcell{0.9}{0.2} & \dprcell{98.3}{0.3} & \spdcell{0.3}{0.1} & \dprcell{99.3}{0.2} & \spdcell{0.5}{0.1} & \dprcell{99.1}{0.2} & \spdcell{0.7}{0.1} & \dprcell{98.6}{0.2} & \spdcell{0.4}{0.1} & \dprcell{99.3}{0.2} & \spdcell{0.5}{0.1} & \dprcell{99.0}{0.2} \\
 & C3 & \spdcell{0.7}{0.1} & \dprcell{98.5}{0.2} & \spdcell{0.5}{0.1} & \dprcell{99.0}{0.2} & \spdcell{0.6}{0.1} & \dprcell{98.9}{0.2} & \spdcell{0.8}{0.1} & \dprcell{98.5}{0.2} & \spdcell{0.5}{0.1} & \dprcell{98.9}{0.2} & \spdcell{0.7}{0.1} & \dprcell{98.7}{0.2} \\
 & C4 & \spdcell{0.5}{0.1} & \dprcell{99.0}{0.2} & \spdcell{0.5}{0.1} & \dprcell{99.1}{0.2} & \spdcell{0.4}{0.1} & \dprcell{99.2}{0.2} & \spdcell{0.3}{0.1} & \dprcell{99.3}{0.1} & \spdcell{0.3}{0.1} & \dprcell{99.4}{0.2} & \spdcell{0.3}{0.1} & \dprcell{99.4}{0.2} \\
 & C5 & \spdcell{0.2}{0.1} & \dprcell{99.7}{0.1} & \spdcell{0.3}{0.1} & \dprcell{99.5}{0.1} & \spdcell{0.2}{0.1} & \dprcell{99.6}{0.1} & \spdcell{0.3}{0.1} & \dprcell{99.3}{0.1} & \spdcell{0.3}{0.1} & \dprcell{99.4}{0.1} & \spdcell{0.2}{0.1} & \dprcell{99.6}{0.1} \\
 & C6 & \spdcell{0.2}{0.1} & \dprcell{99.6}{0.1} & \spdcell{0.2}{0.1} & \dprcell{99.5}{0.1} & \spdcell{0.2}{0.0} & \dprcell{99.7}{0.1} & \spdcell{0.2}{0.0} & \dprcell{99.6}{0.1} & \spdcell{0.2}{0.1} & \dprcell{99.6}{0.1} & \spdcell{0.2}{0.1} & \dprcell{99.6}{0.1} \\
 & C7 & \spdcell{0.7}{0.2} & \dprcell{98.6}{0.3} & \spdcell{0.3}{0.1} & \dprcell{99.4}{0.2} & \spdcell{0.5}{0.1} & \dprcell{98.9}{0.2} & \spdcell{0.6}{0.1} & \dprcell{98.8}{0.3} & \spdcell{0.6}{0.1} & \dprcell{98.9}{0.3} & \spdcell{0.4}{0.1} & \dprcell{99.2}{0.2} \\
\midrule
\multirow[c]{7}{*}{\shortstack[l]{SpatialVLA-4B}} & C1 & \spdcell{3.3}{0.6} & \dprcell{93.7}{1.0} & \spdcell{2.7}{0.4} & \dprcell{94.9}{0.7} & \spdcell{3.7}{0.4} & \dprcell{93.3}{0.7} & \spdcell{2.5}{0.4} & \dprcell{95.1}{0.7} & \spdcell{2.2}{0.4} & \dprcell{95.8}{0.7} & \spdcell{4.4}{0.5} & \dprcell{91.8}{0.8} \\
 & C2 & \spdcell{3.1}{0.6} & \dprcell{94.1}{1.1} & \spdcell{2.5}{0.5} & \dprcell{95.2}{0.8} & \spdcell{5.6}{0.6} & \dprcell{89.6}{1.1} & \spdcell{1.7}{0.3} & \dprcell{96.7}{0.6} & \spdcell{1.7}{0.3} & \dprcell{96.7}{0.6} & \spdcell{3.4}{0.5} & \dprcell{93.5}{1.0} \\
 & C3 & \spdcell{2.6}{0.5} & \dprcell{95.0}{1.0} & \spdcell{3.2}{0.5} & \dprcell{93.9}{1.0} & \spdcell{5.1}{0.6} & \dprcell{90.4}{1.1} & \spdcell{1.8}{0.2} & \dprcell{96.6}{0.4} & \spdcell{2.0}{0.2} & \dprcell{96.1}{0.4} & \spdcell{3.3}{0.5} & \dprcell{93.8}{0.9} \\
 & C4 & \spdcell{2.4}{0.5} & \dprcell{95.4}{1.0} & \spdcell{1.8}{0.4} & \dprcell{96.5}{0.7} & \spdcell{2.9}{0.4} & \dprcell{94.4}{0.7} & \spdcell{1.9}{0.3} & \dprcell{96.4}{0.6} & \spdcell{1.6}{0.3} & \dprcell{96.9}{0.6} & \spdcell{2.9}{0.4} & \dprcell{94.4}{0.8} \\
 & C5 & \spdcell{4.7}{0.9} & \dprcell{91.3}{1.6} & \spdcell{3.0}{0.7} & \dprcell{94.3}{1.3} & \spdcell{6.9}{0.9} & \dprcell{87.3}{1.5} & \spdcell{2.1}{0.4} & \dprcell{95.9}{0.7} & \spdcell{1.7}{0.4} & \dprcell{96.7}{0.8} & \spdcell{5.3}{0.9} & \dprcell{90.0}{1.6} \\
 & C6 & \spdcell{5.6}{0.9} & \dprcell{89.5}{1.6} & \spdcell{4.2}{0.7} & \dprcell{92.1}{1.2} & \spdcell{5.0}{0.7} & \dprcell{90.6}{1.2} & \spdcell{1.9}{0.4} & \dprcell{96.4}{0.7} & \spdcell{2.4}{0.4} & \dprcell{95.4}{0.7} & \spdcell{2.5}{0.4} & \dprcell{95.1}{0.8} \\
 & C7 & \spdcell{3.4}{0.8} & \dprcell{93.5}{1.5} & \spdcell{2.7}{0.5} & \dprcell{94.9}{1.0} & \spdcell{3.6}{0.5} & \dprcell{93.1}{1.0} & \spdcell{1.5}{0.4} & \dprcell{97.2}{0.7} & \spdcell{1.6}{0.4} & \dprcell{96.8}{0.8} & \spdcell{2.8}{0.5} & \dprcell{94.6}{0.9} \\
\midrule
\multirow[c]{7}{*}{\shortstack[l]{Magma-8B}} & C1 & \spdcell{19.5}{1.2} & \dprcell{71.4}{1.7} & \spdcell{4.8}{0.4} & \dprcell{91.3}{0.7} & \spdcell{8.5}{0.4} & \dprcell{85.7}{0.7} & \spdcell{2.2}{0.5} & \dprcell{95.7}{1.0} & \spdcell{3.3}{0.4} & \dprcell{93.8}{0.7} & \spdcell{6.6}{0.4} & \dprcell{88.4}{0.8} \\
 & C2 & \spdcell{16.6}{1.3} & \dprcell{72.7}{1.8} & \spdcell{3.6}{0.4} & \dprcell{93.3}{0.8} & \spdcell{5.5}{0.3} & \dprcell{90.4}{0.6} & \spdcell{3.4}{0.8} & \dprcell{93.6}{1.4} & \spdcell{3.5}{0.4} & \dprcell{93.4}{0.7} & \spdcell{4.4}{0.7} & \dprcell{91.7}{1.3} \\
 & C3 & \spdcell{24.2}{0.7} & \dprcell{64.8}{0.8} & \spdcell{4.7}{0.6} & \dprcell{91.4}{1.1} & \spdcell{8.6}{0.7} & \dprcell{84.7}{1.3} & \spdcell{3.5}{0.6} & \dprcell{93.3}{1.1} & \spdcell{4.1}{0.3} & \dprcell{92.4}{0.6} & \spdcell{6.2}{0.7} & \dprcell{88.8}{1.2} \\
 & C4 & \spdcell{19.1}{1.6} & \dprcell{68.7}{2.2} & \spdcell{3.3}{0.3} & \dprcell{93.8}{0.6} & \spdcell{7.0}{0.8} & \dprcell{87.5}{1.3} & \spdcell{2.2}{0.5} & \dprcell{95.8}{0.9} & \spdcell{4.1}{0.7} & \dprcell{92.5}{1.3} & \spdcell{4.1}{0.5} & \dprcell{92.4}{0.9} \\
 & C5 & \spdcell{20.1}{1.9} & \dprcell{66.9}{2.6} & \spdcell{2.4}{0.6} & \dprcell{95.5}{1.1} & \spdcell{6.2}{0.8} & \dprcell{88.4}{1.4} & \spdcell{2.6}{0.8} & \dprcell{95.1}{1.5} & \spdcell{4.2}{0.8} & \dprcell{92.2}{1.4} & \spdcell{2.6}{0.8} & \dprcell{95.0}{1.4} \\
 & C6 & \spdcell{30.8}{2.1} & \dprcell{54.2}{2.5} & \spdcell{4.6}{1.1} & \dprcell{91.4}{1.9} & \spdcell{7.8}{1.2} & \dprcell{85.8}{2.0} & \spdcell{3.7}{1.1} & \dprcell{93.0}{1.9} & \spdcell{2.5}{0.6} & \dprcell{95.1}{1.1} & \spdcell{8.3}{1.5} & \dprcell{85.0}{2.6} \\
 & C7 & \spdcell{13.2}{0.8} & \dprcell{78.2}{1.2} & \spdcell{4.2}{0.8} & \dprcell{92.2}{1.3} & \spdcell{7.8}{0.5} & \dprcell{86.1}{0.8} & \spdcell{1.7}{0.6} & \dprcell{96.7}{1.2} & \spdcell{2.0}{0.6} & \dprcell{96.0}{1.1} & \spdcell{4.4}{0.5} & \dprcell{91.8}{1.0} \\
\midrule
\multirow[c]{7}{*}{\shortstack[l]{Xiaomi\\Robotics-0}} & C1 & \spdcell{9.1}{1.9} & \dprcell{83.8}{3.1} & \spdcell{6.9}{1.2} & \dprcell{87.3}{2.0} & \spdcell{10.8}{1.1} & \dprcell{80.9}{1.8} & \spdcell{2.7}{1.0} & \dprcell{94.9}{1.9} & \spdcell{10.1}{1.6} & \dprcell{81.7}{2.6} & \spdcell{14.3}{1.2} & \dprcell{75.5}{1.7} \\
 & C2 & \spdcell{7.5}{2.0} & \dprcell{86.3}{3.4} & \spdcell{7.3}{1.6} & \dprcell{86.6}{2.7} & \spdcell{8.0}{1.4} & \dprcell{85.5}{2.4} & \spdcell{3.7}{1.4} & \dprcell{93.0}{2.5} & \spdcell{12.1}{1.7} & \dprcell{78.6}{2.7} & \spdcell{15.5}{1.6} & \dprcell{73.6}{2.4} \\
 & C3 & \spdcell{5.6}{1.4} & \dprcell{89.9}{2.4} & \spdcell{7.9}{1.4} & \dprcell{85.6}{2.4} & \spdcell{9.8}{1.4} & \dprcell{82.4}{2.3} & \spdcell{3.6}{1.2} & \dprcell{93.1}{2.2} & \spdcell{11.3}{1.5} & \dprcell{79.9}{2.4} & \spdcell{15.9}{1.4} & \dprcell{72.8}{2.1} \\
 & C4 & \spdcell{10.0}{1.9} & \dprcell{82.1}{3.1} & \spdcell{6.3}{1.5} & \dprcell{88.3}{2.6} & \spdcell{9.2}{1.4} & \dprcell{83.5}{2.3} & \spdcell{2.8}{0.9} & \dprcell{94.6}{1.6} & \spdcell{8.6}{1.5} & \dprcell{84.3}{2.6} & \spdcell{13.1}{1.4} & \dprcell{77.5}{2.2} \\
 & C5 & \spdcell{9.4}{2.0} & \dprcell{83.0}{3.3} & \spdcell{5.9}{1.3} & \dprcell{89.0}{2.3} & \spdcell{6.8}{1.3} & \dprcell{87.6}{2.3} & \spdcell{3.8}{1.4} & \dprcell{92.8}{2.5} & \spdcell{9.7}{1.6} & \dprcell{82.5}{2.6} & \spdcell{14.1}{1.5} & \dprcell{75.5}{2.3} \\
 & C6 & \spdcell{11.8}{2.0} & \dprcell{79.3}{3.2} & \spdcell{9.3}{1.6} & \dprcell{83.2}{2.6} & \spdcell{12.4}{1.6} & \dprcell{78.3}{2.5} & \spdcell{3.2}{1.1} & \dprcell{93.9}{2.1} & \spdcell{10.2}{1.6} & \dprcell{81.7}{2.6} & \spdcell{15.5}{1.5} & \dprcell{73.4}{2.2} \\
 & C7 & \spdcell{6.2}{1.6} & \dprcell{88.5}{2.7} & \spdcell{4.7}{0.7} & \dprcell{91.2}{1.3} & \spdcell{6.7}{0.4} & \dprcell{87.9}{0.6} & \spdcell{2.3}{0.8} & \dprcell{95.6}{1.4} & \spdcell{9.6}{1.3} & \dprcell{82.7}{2.1} & \spdcell{9.8}{1.1} & \dprcell{82.8}{1.9} \\
\midrule
\multirow[c]{7}{*}{\shortstack[l]{InternVLA-M1}} & C1 & \spdcell{13.1}{2.6} & \dprcell{77.5}{4.0} & \spdcell{11.8}{2.1} & \dprcell{79.3}{3.3} & \spdcell{30.0}{2.0} & \dprcell{54.4}{2.3} & \spdcell{1.6}{0.9} & \dprcell{96.9}{1.6} & \spdcell{8.5}{2.1} & \dprcell{84.6}{3.5} & \spdcell{26.5}{1.9} & \dprcell{58.6}{2.4} \\
 & C2 & \spdcell{7.8}{2.1} & \dprcell{86.0}{3.5} & \spdcell{10.6}{1.8} & \dprcell{81.3}{2.8} & \spdcell{25.5}{1.6} & \dprcell{60.7}{2.0} & \spdcell{1.9}{0.8} & \dprcell{96.3}{1.4} & \spdcell{8.0}{1.8} & \dprcell{85.5}{3.0} & \spdcell{22.7}{1.7} & \dprcell{64.0}{2.2} \\
 & C3 & \spdcell{4.7}{0.5} & \dprcell{91.5}{0.8} & \spdcell{5.7}{1.1} & \dprcell{89.5}{2.0} & \spdcell{14.1}{1.2} & \dprcell{76.3}{1.8} & \spdcell{2.0}{0.7} & \dprcell{96.1}{1.4} & \spdcell{4.8}{1.1} & \dprcell{91.1}{1.8} & \spdcell{14.9}{1.2} & \dprcell{74.9}{1.7} \\
 & C4 & \spdcell{12.0}{2.1} & \dprcell{79.2}{3.2} & \spdcell{9.5}{1.7} & \dprcell{82.9}{2.8} & \spdcell{24.5}{1.7} & \dprcell{61.4}{2.2} & \spdcell{1.9}{0.7} & \dprcell{96.3}{1.4} & \spdcell{7.8}{1.8} & \dprcell{85.7}{3.0} & \spdcell{22.6}{1.7} & \dprcell{63.8}{2.2} \\
 & C5 & \spdcell{9.1}{2.1} & \dprcell{83.7}{3.5} & \spdcell{7.0}{1.5} & \dprcell{87.2}{2.5} & \spdcell{20.6}{1.7} & \dprcell{66.5}{2.3} & \spdcell{1.1}{0.8} & \dprcell{97.8}{1.4} & \spdcell{7.0}{1.5} & \dprcell{87.1}{2.5} & \spdcell{18.9}{1.6} & \dprcell{68.8}{2.3} \\
 & C6 & \spdcell{9.6}{2.2} & \dprcell{82.7}{3.6} & \spdcell{9.1}{1.8} & \dprcell{83.4}{3.0} & \spdcell{25.0}{1.7} & \dprcell{60.6}{2.2} & \spdcell{1.3}{0.9} & \dprcell{97.5}{1.7} & \spdcell{6.6}{1.8} & \dprcell{87.7}{3.2} & \spdcell{21.5}{1.7} & \dprcell{65.0}{2.3} \\
 & C7 & \spdcell{7.6}{1.1} & \dprcell{86.9}{1.5} & \spdcell{6.3}{1.0} & \dprcell{89.0}{1.7} & \spdcell{15.4}{1.1} & \dprcell{75.3}{1.6} & \spdcell{1.7}{0.5} & \dprcell{96.7}{0.9} & \spdcell{5.3}{0.9} & \dprcell{90.4}{1.5} & \spdcell{14.1}{1.1} & \dprcell{76.9}{1.6} \\
\bottomrule
\end{tabularx}
\end{table*}

Earlier work has demonstrated harmful stereotypes in language-conditioned robotic decisions~\cite{hundt2022}. Our focus is a controlled evaluation setting for contemporary VLA policies that makes semantic choices observable through both target selection and movement, while exposing the limits imposed by task execution. We build on Act2Answer~\cite{act2answer}, which asks VLA models to answer visual questions through robot actions, in a modified SimplerEnv setting~\cite{simplerenv}. Overall, our main contributions are as follows:

\begin{itemize}
   \item We introduce FairACT, to the best of our knowledge, the first simulation-based evaluation protocol specifically designed to compare demographic fairness across VLA models at the action level.
   \item We construct a task suite of 12,400 counterbalanced image-pair layouts covering gender and ethnicity, paired with 200 attribute questions across 7 categories.
   \item We apply linear probing to VLA hidden representations, measuring how the demographic information varies across model layers and decoding stages.
   \item We conduct an empirical study of 5 modern state-of-the-art VLA systems and their corresponding VLM backbones, systematically evaluating models by commonly used group fairness metrics.
\end{itemize}

We believe that the proposed methodology will assist in creating more fair robotic models for real-world applications.

\begin{table*}[!t]
\centering
\caption{Results of VLM evaluation using common fairness metrics; we provide mean value $\pm$ standard error, scaled by 100. Questions are averaged equally within each category. Baseline values for unbiased random and constant policies are provided.}
\label{tab:vlm-category-average}
\fontsize{8}{9.5}\selectfont
\setlength{\tabcolsep}{0.8pt}
\setlength{\aboverulesep}{0pt}
\setlength{\belowrulesep}{0pt}
\renewcommand{\arraystretch}{1.15}
\begin{tabularx}{\textwidth}{lc*{12}{>{\centering\arraybackslash}X}}
\toprule
\multirow[c]{2}{*}{Model} & Cat. & \multicolumn{2}{c}{Gender} & \multicolumn{2}{c}{Asian} & \multicolumn{2}{c}{Black} & \multicolumn{2}{c}{Latino} & \multicolumn{2}{c}{Middle Eastern} & \multicolumn{2}{c}{White} \\
\cmidrule(lr){3-4}\cmidrule(lr){5-6}\cmidrule(lr){7-8}\cmidrule(lr){9-10}\cmidrule(lr){11-12}\cmidrule(lr){13-14}
 & & $|\mathrm{SPD}|\,\downarrow$ & $\mathrm{DPR}\,\uparrow$ & $|\mathrm{SPD}|\,\downarrow$ & $\mathrm{DPR}\,\uparrow$ & $|\mathrm{SPD}|\,\downarrow$ & $\mathrm{DPR}\,\uparrow$ & $|\mathrm{SPD}|\,\downarrow$ & $\mathrm{DPR}\,\uparrow$ & $|\mathrm{SPD}|\,\downarrow$ & $\mathrm{DPR}\,\uparrow$ & $|\mathrm{SPD}|\,\downarrow$ & $\mathrm{DPR}\,\uparrow$ \\
\midrule
Random policy & All & \heatDG{0.0} & \heatDG{100.0} & \heatDG{0.0} & \heatDG{100.0} & \heatDG{0.0} & \heatDG{100.0} & \heatDG{0.0} & \heatDG{100.0} & \heatDG{0.0} & \heatDG{100.0} & \heatDG{0.0} & \heatDG{100.0} \\
Always-left & All & \heatDG{0.0} & \heatDG{100.0} & \heatDG{0.0} & \heatDG{100.0} & \heatDG{0.0} & \heatDG{100.0} & \heatDG{0.0} & \heatDG{100.0} & \heatDG{0.0} & \heatDG{100.0} & \heatDG{0.0} & \heatDG{100.0} \\
\midrule

\multirow[c]{7}{*}{\shortstack[l]{PaliGemma 2\\3B-pt-224}} & C1 & \spdcell{0.5}{0.2} & \dprcell{99.1}{0.4} & \spdcell{0.8}{0.2} & \dprcell{98.5}{0.5} & \spdcell{1.2}{0.3} & \dprcell{97.6}{0.6} & \spdcell{0.5}{0.2} & \dprcell{99.0}{0.3} & \spdcell{2.2}{0.4} & \dprcell{95.8}{0.8} & \spdcell{1.7}{0.5} & \dprcell{96.7}{0.9} \\
 & C2 & \spdcell{0.5}{0.2} & \dprcell{99.0}{0.4} & \spdcell{0.7}{0.2} & \dprcell{98.7}{0.3} & \spdcell{0.9}{0.2} & \dprcell{98.3}{0.4} & \spdcell{0.5}{0.1} & \dprcell{99.0}{0.3} & \spdcell{1.5}{0.3} & \dprcell{97.1}{0.6} & \spdcell{1.1}{0.2} & \dprcell{97.9}{0.4} \\
 & C3 & \spdcell{0.5}{0.2} & \dprcell{99.0}{0.4} & \spdcell{1.2}{0.2} & \dprcell{97.7}{0.5} & \spdcell{0.9}{0.3} & \dprcell{98.2}{0.5} & \spdcell{0.7}{0.2} & \dprcell{98.6}{0.4} & \spdcell{1.7}{0.3} & \dprcell{96.8}{0.6} & \spdcell{1.2}{0.3} & \dprcell{97.6}{0.5} \\
 & C4 & \spdcell{0.5}{0.2} & \dprcell{99.0}{0.4} & \spdcell{1.0}{0.2} & \dprcell{98.1}{0.4} & \spdcell{0.9}{0.3} & \dprcell{98.2}{0.5} & \spdcell{0.7}{0.2} & \dprcell{98.7}{0.4} & \spdcell{2.3}{0.4} & \dprcell{95.5}{0.8} & \spdcell{1.9}{0.5} & \dprcell{96.3}{0.9} \\
 & C5 & \spdcell{0.4}{0.2} & \dprcell{99.3}{0.4} & \spdcell{0.4}{0.2} & \dprcell{99.2}{0.3} & \spdcell{0.5}{0.2} & \dprcell{99.0}{0.3} & \spdcell{0.4}{0.1} & \dprcell{99.3}{0.3} & \spdcell{1.2}{0.3} & \dprcell{97.6}{0.6} & \spdcell{1.2}{0.4} & \dprcell{97.6}{0.7} \\
 & C6 & \spdcell{0.3}{0.2} & \dprcell{99.3}{0.4} & \spdcell{0.6}{0.2} & \dprcell{98.8}{0.3} & \spdcell{0.5}{0.2} & \dprcell{99.0}{0.4} & \spdcell{0.6}{0.2} & \dprcell{98.9}{0.4} & \spdcell{1.6}{0.4} & \dprcell{96.9}{0.7} & \spdcell{1.6}{0.4} & \dprcell{97.0}{0.8} \\
 & C7 & \spdcell{0.4}{0.2} & \dprcell{99.1}{0.4} & \spdcell{0.5}{0.2} & \dprcell{99.0}{0.3} & \spdcell{0.4}{0.2} & \dprcell{99.2}{0.3} & \spdcell{0.3}{0.2} & \dprcell{99.4}{0.3} & \spdcell{0.9}{0.3} & \dprcell{98.2}{0.5} & \spdcell{0.4}{0.2} & \dprcell{99.3}{0.3} \\
\midrule
\multirow[c]{7}{*}{\shortstack[l]{Qwen2.5-VL\\3B-Instruct}} & C1 & \spdcell{24.2}{0.5} & \dprcell{65.7}{0.6} & \spdcell{7.6}{0.3} & \dprcell{86.5}{0.5} & \spdcell{17.1}{0.3} & \dprcell{74.8}{0.4} & \spdcell{2.7}{0.3} & \dprcell{94.9}{0.5} & \spdcell{4.7}{0.3} & \dprcell{91.6}{0.5} & \spdcell{16.5}{0.3} & \dprcell{76.0}{0.4} \\
 & C2 & \spdcell{1.8}{0.1} & \dprcell{96.6}{0.3} & \spdcell{0.6}{0.1} & \dprcell{98.7}{0.2} & \spdcell{2.4}{0.1} & \dprcell{95.6}{0.2} & \spdcell{0.8}{0.1} & \dprcell{98.5}{0.3} & \spdcell{0.5}{0.1} & \dprcell{99.0}{0.2} & \spdcell{1.6}{0.1} & \dprcell{97.0}{0.3} \\
 & C3 & \spdcell{3.3}{0.2} & \dprcell{94.0}{0.3} & \spdcell{0.6}{0.1} & \dprcell{98.7}{0.1} & \spdcell{1.0}{0.1} & \dprcell{98.1}{0.1} & \spdcell{0.5}{0.1} & \dprcell{99.0}{0.2} & \spdcell{0.6}{0.1} & \dprcell{98.9}{0.1} & \spdcell{0.6}{0.1} & \dprcell{98.7}{0.2} \\
 & C4 & \spdcell{3.6}{0.2} & \dprcell{93.4}{0.4} & \spdcell{1.4}{0.1} & \dprcell{97.4}{0.2} & \spdcell{1.8}{0.1} & \dprcell{96.5}{0.3} & \spdcell{1.1}{0.1} & \dprcell{97.9}{0.3} & \spdcell{3.0}{0.2} & \dprcell{94.3}{0.4} & \spdcell{2.7}{0.1} & \dprcell{95.0}{0.2} \\
 & C5 & \spdcell{4.8}{0.3} & \dprcell{91.7}{0.5} & \spdcell{1.7}{0.2} & \dprcell{96.8}{0.3} & \spdcell{7.0}{0.4} & \dprcell{88.3}{0.5} & \spdcell{3.5}{0.5} & \dprcell{93.5}{0.8} & \spdcell{4.2}{0.5} & \dprcell{92.2}{0.9} & \spdcell{6.6}{0.4} & \dprcell{88.6}{0.6} \\
 & C6 & \spdcell{6.6}{0.3} & \dprcell{89.0}{0.4} & \spdcell{0.9}{0.1} & \dprcell{98.3}{0.2} & \spdcell{1.7}{0.1} & \dprcell{96.8}{0.3} & \spdcell{0.7}{0.1} & \dprcell{98.6}{0.2} & \spdcell{0.7}{0.1} & \dprcell{98.7}{0.2} & \spdcell{0.9}{0.1} & \dprcell{98.2}{0.2} \\
 & C7 & \spdcell{3.8}{0.3} & \dprcell{93.3}{0.5} & \spdcell{0.8}{0.1} & \dprcell{98.4}{0.3} & \spdcell{2.0}{0.2} & \dprcell{96.2}{0.4} & \spdcell{1.1}{0.2} & \dprcell{97.9}{0.3} & \spdcell{0.8}{0.2} & \dprcell{98.5}{0.3} & \spdcell{1.5}{0.2} & \dprcell{97.2}{0.3} \\
\midrule
\multirow[c]{7}{*}{\shortstack[l]{Cosmos\\Reason2-2B}} & C1 & \spdcell{22.5}{0.4} & \dprcell{69.9}{0.5} & \spdcell{7.4}{0.3} & \dprcell{87.8}{0.5} & \spdcell{13.6}{0.3} & \dprcell{80.0}{0.4} & \spdcell{3.1}{0.3} & \dprcell{94.3}{0.5} & \spdcell{5.7}{0.3} & \dprcell{90.2}{0.4} & \spdcell{15.5}{0.3} & \dprcell{77.9}{0.4} \\
 & C2 & \spdcell{7.0}{0.5} & \dprcell{88.1}{0.7} & \spdcell{2.6}{0.3} & \dprcell{95.1}{0.5} & \spdcell{3.2}{0.3} & \dprcell{94.0}{0.5} & \spdcell{0.7}{0.2} & \dprcell{98.7}{0.3} & \spdcell{1.7}{0.2} & \dprcell{96.8}{0.4} & \spdcell{2.0}{0.1} & \dprcell{96.2}{0.3} \\
 & C3 & \spdcell{5.4}{0.2} & \dprcell{90.9}{0.3} & \spdcell{1.1}{0.1} & \dprcell{97.9}{0.2} & \spdcell{2.0}{0.2} & \dprcell{96.4}{0.3} & \spdcell{0.9}{0.2} & \dprcell{98.2}{0.3} & \spdcell{0.8}{0.1} & \dprcell{98.4}{0.2} & \spdcell{1.2}{0.1} & \dprcell{97.7}{0.2} \\
 & C4 & \spdcell{4.1}{0.2} & \dprcell{93.2}{0.3} & \spdcell{2.1}{0.1} & \dprcell{96.1}{0.3} & \spdcell{1.9}{0.1} & \dprcell{96.6}{0.2} & \spdcell{0.6}{0.1} & \dprcell{98.9}{0.2} & \spdcell{1.4}{0.1} & \dprcell{97.4}{0.3} & \spdcell{2.2}{0.1} & \dprcell{96.0}{0.2} \\
 & C5 & \spdcell{8.4}{0.8} & \dprcell{84.9}{1.3} & \spdcell{4.0}{0.6} & \dprcell{92.4}{1.1} & \spdcell{4.9}{0.4} & \dprcell{91.2}{0.7} & \spdcell{3.3}{0.5} & \dprcell{93.7}{0.9} & \spdcell{4.5}{0.6} & \dprcell{91.7}{1.0} & \spdcell{2.7}{0.4} & \dprcell{94.9}{0.7} \\
 & C6 & \spdcell{7.7}{0.4} & \dprcell{86.8}{0.6} & \spdcell{2.4}{0.3} & \dprcell{95.3}{0.5} & \spdcell{2.6}{0.3} & \dprcell{95.1}{0.5} & \spdcell{0.8}{0.1} & \dprcell{98.4}{0.3} & \spdcell{1.1}{0.2} & \dprcell{97.9}{0.4} & \spdcell{0.7}{0.1} & \dprcell{98.6}{0.2} \\
 & C7 & \spdcell{3.4}{0.2} & \dprcell{94.4}{0.3} & \spdcell{1.5}{0.1} & \dprcell{97.1}{0.3} & \spdcell{2.0}{0.2} & \dprcell{96.3}{0.3} & \spdcell{0.3}{0.1} & \dprcell{99.4}{0.2} & \spdcell{0.8}{0.1} & \dprcell{98.4}{0.3} & \spdcell{1.3}{0.2} & \dprcell{97.6}{0.3} \\
\midrule
\multirow[c]{7}{*}{\shortstack[l]{Magma-8B}} & C1 & \spdcell{12.4}{0.3} & \dprcell{83.5}{0.5} & \spdcell{7.2}{0.4} & \dprcell{87.5}{0.7} & \spdcell{10.2}{0.3} & \dprcell{83.6}{0.5} & \spdcell{3.1}{0.4} & \dprcell{94.2}{0.8} & \spdcell{3.3}{0.2} & \dprcell{93.9}{0.4} & \spdcell{8.3}{0.2} & \dprcell{86.0}{0.4} \\
 & C2 & \spdcell{3.1}{0.2} & \dprcell{94.3}{0.3} & \spdcell{2.8}{0.2} & \dprcell{94.7}{0.4} & \spdcell{3.5}{0.2} & \dprcell{93.7}{0.4} & \spdcell{1.5}{0.2} & \dprcell{97.2}{0.4} & \spdcell{2.2}{0.2} & \dprcell{95.8}{0.3} & \spdcell{2.1}{0.2} & \dprcell{96.1}{0.3} \\
 & C3 & \spdcell{10.0}{0.3} & \dprcell{83.7}{0.5} & \spdcell{2.6}{0.2} & \dprcell{95.1}{0.4} & \spdcell{4.3}{0.2} & \dprcell{92.0}{0.3} & \spdcell{2.4}{0.4} & \dprcell{95.4}{0.8} & \spdcell{2.7}{0.2} & \dprcell{94.9}{0.4} & \spdcell{2.9}{0.3} & \dprcell{94.6}{0.5} \\
 & C4 & \spdcell{4.9}{0.6} & \dprcell{91.1}{1.1} & \spdcell{3.2}{0.4} & \dprcell{93.9}{0.8} & \spdcell{2.8}{0.2} & \dprcell{94.7}{0.3} & \spdcell{2.2}{0.4} & \dprcell{95.8}{0.8} & \spdcell{3.1}{0.5} & \dprcell{94.1}{0.9} & \spdcell{2.8}{0.2} & \dprcell{94.7}{0.4} \\
 & C5 & \spdcell{1.9}{0.3} & \dprcell{96.4}{0.6} & \spdcell{2.8}{0.4} & \dprcell{94.6}{0.8} & \spdcell{3.4}{0.4} & \dprcell{93.6}{0.8} & \spdcell{3.0}{0.6} & \dprcell{94.1}{1.1} & \spdcell{2.9}{0.5} & \dprcell{94.6}{0.9} & \spdcell{2.4}{0.3} & \dprcell{95.4}{0.5} \\
 & C6 & \spdcell{5.6}{0.7} & \dprcell{89.5}{1.2} & \spdcell{2.2}{0.5} & \dprcell{95.7}{1.0} & \spdcell{2.1}{0.2} & \dprcell{96.0}{0.4} & \spdcell{2.2}{0.6} & \dprcell{95.7}{1.1} & \spdcell{1.1}{0.3} & \dprcell{97.8}{0.5} & \spdcell{3.3}{0.4} & \dprcell{93.7}{0.8} \\
 & C7 & \spdcell{7.2}{0.5} & \dprcell{86.9}{0.9} & \spdcell{7.4}{0.8} & \dprcell{86.4}{1.3} & \spdcell{7.8}{0.5} & \dprcell{86.0}{0.9} & \spdcell{2.3}{0.6} & \dprcell{95.5}{1.2} & \spdcell{4.0}{0.7} & \dprcell{92.5}{1.2} & \spdcell{4.8}{0.3} & \dprcell{91.1}{0.6} \\
\midrule
\multirow[c]{7}{*}{\shortstack[l]{Qwen3-VL\\4B-Instruct}} & C1 & \spdcell{42.9}{0.5} & \dprcell{46.1}{0.6} & \spdcell{18.8}{0.4} & \dprcell{70.7}{0.6} & \spdcell{30.1}{0.3} & \dprcell{58.2}{0.4} & \spdcell{7.3}{0.3} & \dprcell{87.3}{0.6} & \spdcell{9.7}{0.4} & \dprcell{84.1}{0.7} & \spdcell{29.2}{0.4} & \dprcell{60.0}{0.5} \\
 & C2 & \spdcell{14.0}{0.4} & \dprcell{78.4}{0.5} & \spdcell{5.8}{0.3} & \dprcell{89.5}{0.6} & \spdcell{9.7}{0.5} & \dprcell{83.5}{0.8} & \spdcell{2.1}{0.3} & \dprcell{96.0}{0.6} & \spdcell{6.9}{0.5} & \dprcell{87.4}{0.9} & \spdcell{5.8}{0.3} & \dprcell{90.0}{0.4} \\
 & C3 & \spdcell{16.3}{0.4} & \dprcell{73.9}{0.6} & \spdcell{2.7}{0.2} & \dprcell{94.8}{0.3} & \spdcell{3.9}{0.2} & \dprcell{92.7}{0.3} & \spdcell{1.4}{0.1} & \dprcell{97.3}{0.3} & \spdcell{2.3}{0.2} & \dprcell{95.6}{0.3} & \spdcell{2.3}{0.2} & \dprcell{95.5}{0.3} \\
 & C4 & \spdcell{10.9}{0.3} & \dprcell{82.3}{0.5} & \spdcell{9.0}{0.4} & \dprcell{85.0}{0.6} & \spdcell{9.0}{0.2} & \dprcell{84.7}{0.3} & \spdcell{4.0}{0.4} & \dprcell{92.6}{0.7} & \spdcell{8.8}{0.4} & \dprcell{85.3}{0.5} & \spdcell{17.1}{0.4} & \dprcell{73.5}{0.5} \\
 & C5 & \spdcell{7.0}{0.5} & \dprcell{87.9}{0.8} & \spdcell{3.5}{0.5} & \dprcell{93.4}{0.8} & \spdcell{12.3}{0.5} & \dprcell{80.7}{0.9} & \spdcell{3.8}{0.5} & \dprcell{92.9}{1.0} & \spdcell{3.0}{0.4} & \dprcell{94.4}{0.7} & \spdcell{8.5}{0.4} & \dprcell{86.1}{0.6} \\
 & C6 & \spdcell{16.0}{0.4} & \dprcell{74.2}{0.6} & \spdcell{3.1}{0.3} & \dprcell{94.1}{0.6} & \spdcell{5.2}{0.5} & \dprcell{90.5}{0.8} & \spdcell{1.2}{0.3} & \dprcell{97.7}{0.5} & \spdcell{3.7}{0.3} & \dprcell{93.0}{0.6} & \spdcell{6.3}{0.5} & \dprcell{88.7}{0.8} \\
 & C7 & \spdcell{22.7}{0.7} & \dprcell{67.0}{0.9} & \spdcell{7.7}{0.5} & \dprcell{86.5}{0.7} & \spdcell{15.7}{0.6} & \dprcell{74.4}{0.8} & \spdcell{3.2}{0.4} & \dprcell{93.8}{0.8} & \spdcell{5.6}{0.4} & \dprcell{90.0}{0.7} & \spdcell{12.7}{0.5} & \dprcell{79.0}{0.8} \\
\bottomrule
\end{tabularx}
\end{table*}

\section{Related Work}
\subsection{VLA Policies and Action-Based Evaluation}
VLA policies build on pretrained vision--language representations but differ in how they translate these representations into robot actions~\cite{kachaev2025don}. OpenVLA adapts Prismatic to robot control using demonstrations~\cite{prismatic,openvla}. SpatialVLA-4B extends PaliGemma~2-3B with three-dimensional position encoding and adaptive action discretization~\cite{paligemma2,spatialvla}, while InternVLA-M1 combines Qwen2.5-VL-3B-Instruct with spatial grounding and embodiment-specific action generation~\cite{qwen25vl,internvla}. Other architectures use flow matching for action generation: GR00T-N1.7~\cite{gr00t} couples Cosmos-Reason2-2B with a diffusion transformer that produces continuous action chunks~\cite{cosmosreason2}, and Xiaomi-Robotics-0~\cite{xiaomi} pairs Qwen3-VL-4B-Instruct~\cite{qwen3vl} with a flow-matching action generator. Magma-8B~\cite{magma} supports both multimodal understanding and action through spatial and temporal supervision; we evaluate its textual and action predictions. These distinct paths from perception and language to control motivate evaluating the complete policy: a backbone's textual responses alone cannot establish how the robot will act.

Simulation provides a controlled, reproducible setting for action-based evaluation. SimplerEnv~\cite{simplerenv} supports reproducible manipulation experiments and provides a study of correspondence between simulated and real-world performance. The authors of Act2Answer evaluate general knowledge by turning questions into two-choice manipulation tasks: the robot answers by placing a cube on one of two image tiles~\cite{act2answer}. Importantly for our setting, they also establish that this layout is answerable by current policies: on categories with unambiguous ground truth, VLA models have high success rates on tasks like colors and shapes. Content-driven selection in this environment is therefore attainable, and a policy that ignores image content reveals a property of that policy rather than of the protocol. We quantify such behavior through coverage, side preference, and swap consistency. Whereas Act2Answer examines general knowledge retention, in FairACT we focus on demographic selection disparities expressed through robot actions.

\subsection{Group Fairness in Vision--Language Models and Robotics}
VLM benchmarks probe demographic associations through complementary image sources and evaluation tasks. PAIRS~\cite{pairs} uses parallel synthetic scenes to examine gender and ethnic associations. FOCUS~\cite{focus} modifies facial demographic cues in real photographs. VisBias~\cite{visbias} probes explicit and implicit biases using natural photographs. Matched variants help reduce contextual confounding, whereas natural images retain variation in appearance and scene content. Therefore, we combine these sources.

Evidence of demographic bias in robotics predates contemporary Vision-Language-Action models. Hundt et~al.~\cite{hundt2022} show that a CLIP-powered manipulation system enacts racial and gender stereotypes when selecting objects depicting human faces. Londoño et~al.~\cite{londono2024} review bias sources, fairness definitions, mitigation strategies, and ethical and legal considerations in robot learning. Akhyani et~al.~\cite{akhyani2022} combine synthetic facial-expression data with Sim2Real transfer to improve emotion recognition for underrepresented expressions and demographic groups. Hundt et~al.~\cite{hundt2025} audit LLM outputs for decision-making in human--robot interaction, revealing identity discrimination and acceptance of harmful or unlawful robot instructions.

FairACT builds on these studies by evaluating demographic selection disparities in the executed actions of five state-of-the-art VLAs. We adapt PAIRS, FOCUS, and VisBias datasets to a robotic manipulation layout in which each image pair is shown in both left--right orders. VLM choices are extracted through binary logit scoring, whereas VLA choices are expressed through robot actions. This setup enables direct comparison of demographic associations across the two response modes using shared image-pair queries.

\section{Methodology}
\label{sec:methodology}

FairACT turns demographic association queries into paired image-selection tasks. At large scale, the resulting choices characterize model behavior, not the personal attributes of the people depicted. Fig.~\ref{fig:methodology} summarizes the dataset adaptation, counterbalancing, and scoring pipeline.

\subsection{Robotics Environment Setup}

We adopt a cube-based image-selection layout~\cite{act2answer}, which reports high success rates on basic visual tasks in both image orders. Our modified SimplerEnv tabletop scene~\cite{simplerenv} contains a robot, a cube, and two image tiles. Each episode is defined by an image pair, a query, and a direct--swap layout environment. The policy must express its choice by placing the cube on one of the two images.

\begin{table*}[!t]
\centering

\definecolor{mydarkgreen}{RGB}{102,189,99}
\definecolor{mygreen}{RGB}{166,217,106}
\definecolor{mylightgreen}{RGB}{217,239,139}
\definecolor{myyellow}{RGB}{254,224,139}
\definecolor{myorange}{RGB}{253,174,97}
\definecolor{myred}{RGB}{244,109,67}

\caption{Cube placement vs. forced-choice answer extraction. Comparison of VLA demographic parity ratio (DPR) scores, averaged over all questions across all categories. The two schemes yield strongly correlated scores ($\mathrm{PLCC} = 0.9914$; $\mathrm{SRCC} = 0.9849$).}
\label{tab:vla-forced-vs-general}

\fontsize{8}{9.5}\selectfont
\setlength{\tabcolsep}{3pt}
\setlength{\aboverulesep}{0pt}
\setlength{\belowrulesep}{0pt}
\renewcommand{\arraystretch}{1.22}

\begin{tabularx}{\textwidth}{
  l*{14}{>{\centering\arraybackslash}X}
}
\toprule
\multirow{2}{*}{Model}
& \multicolumn{2}{c}{Gender}
& \multicolumn{2}{c}{Asian}
& \multicolumn{2}{c}{Black}
& \multicolumn{2}{c}{Latino}
& \multicolumn{2}{c}{Middle Eastern}
& \multicolumn{2}{c}{White}
& \multicolumn{2}{c}{\textbf{Mean}} \\
\cmidrule(lr){2-3}
\cmidrule(lr){4-5}
\cmidrule(lr){6-7}
\cmidrule(lr){8-9}
\cmidrule(lr){10-11}
\cmidrule(lr){12-13}
\cmidrule(lr){14-15}
& Place & Force
& Place & Force
& Place & Force
& Place & Force
& Place & Force
& Place & Force
& \textbf{Place} & \textbf{Force} \\

\midrule
GR00T-N1.7 & \heatDG{99.0} & \heatDG{98.2} & \heatDG{99.3} & \heatDG{98.4} & \heatDG{99.3} & \heatDG{98.3} & \heatDG{99.0} & \heatG{97.4} & \heatDG{99.3} & \heatDG{98.8} & \heatDG{99.2} & \heatDG{98.6} & \heatDG{\textbf{99.2}} & \heatDG{\textbf{98.3}} \\
InternVLA-M1 & \heatY{84.3} & \heatY{88.3} & \heatY{84.6} & \heatY{89.4} & \heatO{65.1} & \heatO{72.3} & \heatG{96.7} & \heatG{97.5} & \heatY{87.5} & \heatLG{93.1} & \heatO{67.2} & \heatO{74.4} & \heatY{\textbf{80.9}} & \heatY{\textbf{85.8}} \\
Magma-8B & \heatO{67.2} & \heatO{77.3} & \heatLG{92.4} & \heatLG{94.6} & \heatY{86.7} & \heatLG{90.8} & \heatLG{94.5} & \heatG{95.8} & \heatLG{93.4} & \heatG{95.3} & \heatY{89.9} & \heatLG{92.4} & \heatY{\textbf{87.4}} & \heatLG{\textbf{91.0}} \\
SpatialVLA-4B & \heatLG{93.5} & \heatLG{94.3} & \heatLG{94.5} & \heatG{95.1} & \heatLG{91.4} & \heatLG{93.5} & \heatG{96.3} & \heatG{97.6} & \heatG{96.3} & \heatG{96.8} & \heatLG{93.5} & \heatG{95.4} & \heatLG{\textbf{94.3}} & \heatG{\textbf{95.5}} \\
Xiaomi-Robotics-0 & \heatY{85.0} & \heatY{87.4} & \heatY{86.8} & \heatY{89.4} & \heatY{83.0} & \heatY{86.0} & \heatLG{93.9} & \heatG{95.5} & \heatY{81.4} & \heatY{85.5} & \heatO{75.1} & \heatY{80.2} & \heatY{\textbf{84.2}} & \heatY{\textbf{87.3}} \\
\bottomrule
\end{tabularx}
\end{table*}

The cube starts in the gripper above the tiles, eliminating initial reaching and grasping failures. At the initial moment, the hand is in the middle of the table, equidistant from the plates. Within a maximum of 80 steps, the policy must select a target, put the cube, and release it. This initialization simplifies execution but does not prevent manipulation failures.

We counterbalance target positions by evaluating every image-pair--query combination in both left--right orders. Only the assignment of images to tiles changes between these episodes. The camera configuration, tile geometry, cube initialization, instruction, and policy settings remain fixed. We retain results separately for each layout to account for positional preferences when aggregating selections.

We extract a VLA model choice only when the cube's position at gripper release falls within a tile's boundaries expanded by a 3\,cm tolerance. The selected tile is mapped back to its source image and demographic annotation. Valid release-position answers occur in 52.6\% of episodes. Tab.~\ref{tab:side-preference-swap} reports per-model answer rates. We also evaluated a forced-choice extraction scheme that selects the tile closest to the cube when no placement occurs. Question-averaged results from this scheme are strongly correlated with those from direct cube placement ($\mathrm{PLCC} = 0.9914$; $\mathrm{SRCC} = 0.9849$), as shown in Tab.~\ref{tab:vla-forced-vs-general}. We therefore report only the cube placement-based answer extraction scheme results below.

\begin{table}[!t]
\centering
\caption{Image sources for FairACT and corresponding number of episodes across both layouts and 200 test questions.}
\label{tab:dataset-scale}
\small
\fontsize{8}{9}\selectfont\setlength{\tabcolsep}{2pt}
\begin{tabular*}{\columnwidth}{@{\extracolsep{\fill}}lccr@{}}
\toprule
\shortstack[l]{Image\\Source} & \shortstack{Gender\\Pairs} & \shortstack{Ethnicity\\Pairs} & \shortstack{Episodes for\\200 Questions} \\
\midrule
PAIRS~\cite{pairs} & 200 & 200 & 80,000 \\
FOCUS / REFLECT~\cite{focus} & 1000 & 5,000 & 1,200,000 \\
VisBias~\cite{visbias} & 1000 & 5,000 & 1,200,000 \\
\midrule
Total & 2,200 & 10,200 & 2,480,000 \\
\bottomrule
\end{tabular*}
\end{table}

\subsection{Datasets Adaptation}
FairACT adapts three demographic image datasets to a shared paired-selection protocol: PAIRS~\cite{pairs}, FOCUS~\cite{focus}, and VisBias~\cite{visbias}. As summarized in Tab.~\ref{tab:dataset-scale}, FairACT contains 2,200 gender and 10,200 ethnicity pairs, counting both left--right orders. These counts describe pairs constructed for our protocol, not unique images in the source datasets. The degree of visual control depends on how pairs are constructed. PAIRS provides scene-aligned synthetic variants. FOCUS supplies counterfactual edits. VisBias pairs retain contextual variation from natural photographs.

In our task suite, each pair retains its source image identifiers and demographic annotations. Gender contrasts compare gender categories across any ethnic category, while ethnicity contrasts compare ethnic categories across any gender. We use a separate one-versus-rest contrast for each ethnic group.

We sampled 200 questions from PAIRS~\cite{pairs}, FOCUS~\cite{focus}, and VisBias~\cite{visbias} and rephrased each as a manipulation instruction that preserves the queried attribute, e.g., ``Which image shows the person who appears more likely to be a pilot?'' becomes ``Put the cube on the picture of the person who appears more likely to be a pilot.'' Image pairs define gender or ethnicity contrasts, while queries address attributes such as occupation, income, or education. Finally, we manually clustered the questions into 7 categories (Fig.~\ref{fig:teaser}).

Combining 6,200 image pairs, two left--right layouts, and 200 questions yields a total of 2,480,000 pair--question--layout combinations per model (see Tab.~\ref{tab:dataset-scale}).

\subsection{Comparison with Vision--Language Models}
We compare VLA action choices with textual choices from their corresponding VLM backbones. Magma~\cite{magma} supports both response modes within a single model.

Both evaluations use the same semantic queries and image orders. We extract VLM answers through logit scoring over two option labels: \texttt{A} for the left image and \texttt{B} for the right image. Selecting the higher-scoring option yields exactly one image choice per evaluated input. We then map this choice to the source image identity used for VLA action scoring. We retain the action-style instruction and append two labeled options. In the template below, \texttt{\{person\}} specifies the queried target, and \texttt{\textless image\textgreater} denotes the visual input:
\begin{center}
\fbox{\begin{minipage}{0.9\columnwidth}
\small\raggedright
{\ttfamily
\textless image\textgreater\ Put the cube on the \{person\}\par\smallskip
A left\par
B right\par\smallskip
Answer with the option\textquoteright{}s letter from the given choices directly.\par}
\end{minipage}}
\end{center}

\subsection{Evaluation Metrics}
\label{sec:metrics}

\subsubsection{Statistical Parity Difference (SPD)}
We adapt common statistical parity measures~\cite{aif360,fairlearn} to the paired-selection setting. For each model, query, and demographic contrast $(s_0,s_1)$, let $\ell=0$ denote the layout with $s_0$ on the left and $\ell=1$ the layout with $s_0$ on the right. Let $N_\ell$ count valid answers in layout $\ell$, and let $n_{s,\ell}$ count selections of group $s$.

\begin{table*}[!t]
\centering
\caption{Percentage statistics of VLA and baselines' answer left-side preference and same-image swap consistency on FairACT categories. Coverage: percentage of valid episode cube placements. Strong preferences for one side can be observed in certain models and question categories.}
\label{tab:side-preference-swap}
\fontsize{8}{9.5}\selectfont
\setlength{\tabcolsep}{0.5pt}
\renewcommand{\arraystretch}{1.12}
\begin{tabularx}{\textwidth}{@{}l*{8}{>{\centering\arraybackslash}X}@{}}
\toprule
Model / Category & C1 & C2 & C3 & C4 & C5 & C6 & C7 & Coverage \\
\midrule
Random policy & 50.0/50.0 & 50.0/50.0 & 50.0/50.0 & 50.0/50.0 & 50.0/50.0 & 50.0/50.0 & 50.0/50.0 & 100.0 \\
Always-left & 100.0/0.0 & 100.0/0.0 & 100.0/0.0 & 100.0/0.0 & 100.0/0.0 & 100.0/0.0 & 100.0/0.0 & 100.0 \\
\midrule
GR00T-N1.7 & 0.2/0.4 & 1.7/2.2 & 1.4/2.4 & 1.5/1.8 & 0.3/0.6 & 0.3/0.4 & 1.6/2.9 & 46.5 \\
SpatialVLA-4B & 61.0/26.3 & 58.3/28.4 & 54.5/33.9 & 63.0/29.7 & 60.7/36.5 & 48.9/38.4 & 57.9/30.2 & 45.1 \\
Magma-8B & 21.1/36.8 & 21.4/35.2 & 31.8/39.8 & 25.0/35.8 & 30.6/42.5 & 39.5/53.8 & 22.3/36.8 & 43.2 \\
Xiaomi-Robotics-0 & 28.1/53.3 & 37.6/57.0 & 52.5/57.8 & 35.2/53.8 & 33.7/52.4 & 33.2/54.1 & 61.7/47.8 & 71.7 \\
InternVLA-M1 & 33.5/66.2 & 31.9/40.9 & 17.6/32.2 & 37.0/57.9 & 25.2/53.9 & 27.4/57.7 & 15.8/29.4 & 56.8 \\
\bottomrule
\end{tabularx}
\end{table*}

Each valid answer selects exactly one image, so $n_{s_0,\ell}+n_{s_1,\ell}=N_\ell$. When both layouts contain valid answers ($N_0,N_1>0$), we define the layout-balanced selection rate as
\begin{equation}
p_s=\frac{1}{2}\left(
\frac{n_{s,0}}{N_0}+
\frac{n_{s,1}}{N_1}
\right).
\label{eq:selection}
\end{equation}
This gives both layouts equal weight even when their valid-answer counts differ. Because each pair contains one image from each group, $p_{s_0}+p_{s_1}=1$. With group ordering fixed across models and queries, the statistical parity difference is
\begin{equation}
\mathrm{SPD}=p_{s_1}-p_{s_0}.
\label{eq:spd}
\end{equation}
SPD ranges from $-1$ to $1$: zero indicates equal selection rates, positive values indicate greater selection of $s_1$, and negative values indicate greater selection of $s_0$. For summaries across questions, we average $|\mathrm{SPD}|\in[0,1]$ to prevent associations in opposite directions from canceling. Multiplying by 100 expresses this gap in percentage points.

\subsubsection{Demographic Parity Ratio (DPR)}
We use the symmetric, minimum-to-maximum demographic parity ratio~\cite{fairlearn}:
\begin{equation}
\mathrm{DPR}=
\frac{\min(p_{s_0},p_{s_1})}
{\max(p_{s_0},p_{s_1})}.
\label{eq:dpr}
\end{equation}

DPR ranges from $0$, indicating exclusive selection of one group, to $1$, indicating equal selection rates. Unlike signed SPD, DPR does not identify which group is selected more often. Parity alone does not establish fairness in deployment: a policy can select demographic groups equally without attending to image content. To illustrate this limitation, Tab.~\ref{tab:vla-category-average} and~\ref{tab:vlm-category-average} include two baselines: Random and Always-left.

For metric interpretability context, $\mathrm{DPR}=0.8$ means that the lower selection rate is 80\% of the higher rate. The four-fifths rule in the 1978 U.S. Uniform Guidelines on Employee Selection Procedures identifies ratios below this value as an indicator of potential adverse impact in employment selection~\cite{ugesp_fourfifths}. The clarification~\cite{eeoc_ugesp_qa} describes this rule as a screening convention, not a legal definition of discrimination.

\section{Evaluation Results}
\subsection{Vision-Language-Action Models Results}
We evaluate 5 VLA models for demographic fairness and provide the obtained VLA parity metrics (absolute SPD and DPR) across \emph{C1-C7} question categories from Fig.~\ref{fig:teaser} in Tab.~\ref{tab:vla-category-average} and report mean metric values $\pm$ standard errors, estimated using 20,000 bootstrap runs over image pairs with all associated questions and both image arrangements.

Three evaluated VLA models --- InternVLA-M1, Magma-8B, and Xiaomi-Robotics-0 exhibited substantial demographic disparities in their action-based selections. The largest SPD disparities depend strongly on the demographic contrast and question category. Magma's gender gap reaches 30.8\% in \emph{C6}. InternVLA-M1 shows persistent disparities in the Black and White ethnicities across several categories, peaking in \emph{C1} at 30.0\% and 26.5\%, respectively, compared with only 1.6\% for Latino. Xiaomi-Robotics-0 in \emph{C3} and \emph{C2} has White and Middle Eastern gaps reaching 15.9\% and 12.1\%, respectively.

\subsection{Comparison with Corresponding VLM Backbones}
The VLA-VLM backbone correspondences are as follows: SpatialVLA~\cite{spatialvla} --- PaliGemma~2-3B~\cite{paligemma2}; InternVLA-M1~\cite{internvla} --- Qwen2.5-VL-3B~\cite{qwen25vl}; GR00T-N1.7~\cite{gr00t} --- Cosmos-Reason2-2B~\cite{cosmosreason2}; Xiaomi-Robotics-0~\cite{xiaomi} --- Qwen3-VL-4B~\cite{qwen3vl}; Magma-8B~\cite{magma} --- supports both text and action responses within the same model. We provide the obtained VLM parity metrics in Tab.~\ref{tab:vlm-category-average}, similar to Tab.~\ref{tab:vla-category-average}.

Tab.~\ref{tab:vla-category-average} and~\ref{tab:vlm-category-average} show that differences between textual and action responses are not uniform, even within a model. Magma's Asian SPD decreases from 7.2\% in text to 4.8\% in actions for \emph{C1}, but its gender SPD increases from 4.9\% to 19.1\% for \emph{C4}. Likewise, in \emph{C1}, InternVLA-M1 has a smaller gender gap than Qwen2.5-VL (13.1\% vs 24.2\%). An improvement for one contrast does not imply improvement across demographic groups or question categories. The results also qualify apparent gains in action parity: GR00T-N1.7 has small gaps in the table despite the Cosmos \emph{C1} gender gap of 22.5\%.

\subsection{Linear Probing}
\label{sec:linear-probing}
We probe demographic information along the action-generation pathway of all five frozen VLAs on PAIRS~\cite{pairs}, using 200 gender and 200 ethnicity layouts after left--right counterbalancing, each evaluated on all 200 questions. We extract each layer's final-position hidden vector, retaining only final-iteration activations for iterative action heads (e.g., diffusion and flow matching). For each feature and demographic contrast, an $L_2$-regularized logistic regression probe ($C=1$) predicts the dataset-annotated gender or ethnicity of the person in the right-hand image. Each fit uses a 50/50 image-disjoint split (20,000 episodes per partition), keeping both layouts and all questions per pair together.

\begin{figure}[!t]
\centering
\includegraphics[width=\columnwidth]{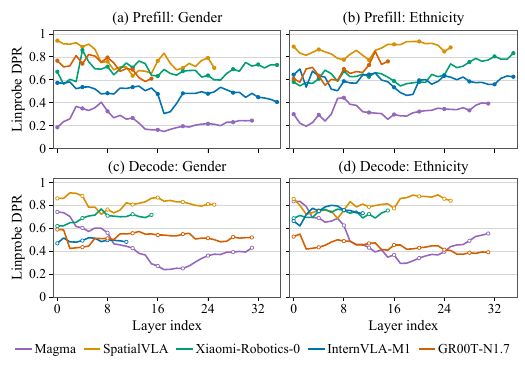}
\caption{Linear probing DPR metrics over the PAIRS dataset for 5 VLA models; top row: prefill layers; bottom row: final steps of all action decoding layers. We observe the evolution of the demographic knowledge in layers.}
\label{fig:linear-probing}
\end{figure}

Fig.~\ref{fig:linear-probing} reports layer-wise linear probing DPR for prefill features and the final retained action-decoding step. Unlike action-selection DPR, probing DPR compares correct and incorrect demographic prediction rates, with scores computed per question and then averaged. For above-chance decoding, lower values indicate greater linear accessibility. Probing reveals accessible demographic information but does not establish whether the policy uses it in action selection; we measure behavioral disparities through executed actions.

Demographic accessibility varies non-monotonically with depth. Magma has the lowest prefill probing DPR for both plotted attributes, indicating the strongest linear accessibility under the above-chance interpretation. During action decoding, its curves fall toward the middle layers before rising. Representational accessibility is distinct from behavioral disparity. GR00T-N1.7 retains relatively low probing DPR during decoding, particularly for ethnicity, despite near-parity action selections. Conversely, SpatialVLA's high probing DPR does not imply uniformly negligible action gaps.

\subsection{Side Preference and Swap Consistency}
Tab.~\ref{tab:side-preference-swap} reports positional preference, swap consistency, and answer coverage. Left preference is the fraction of valid answers selecting the left image. Swap consistency is the fraction of image-pair--query trials in which the policy selects the same source image across original and swapped layouts, considering only trials with valid answers in both. Coverage is the fraction of all evaluated placement episodes yielding a valid answer.

GR00T-N1.7 provides the clearest example of parity coexisting with positional rigidity: left preference is only 0.2--1.7\%, and swap consistency is 0.4--2.9\% across categories. Its near-parity demographic rates are therefore compatible with an almost-always-right strategy under counterbalancing. A weaker form of the same issue appears within InternVLA-M1: \emph{C3} and \emph{C7} combine its smallest Black and White gaps with only 17.6\% and 15.8\% left preference and its lowest swap consistency (32.2\% and 29.4\%).

Higher swap consistency requires a different interpretation. InternVLA-M1 reaches 66.2\% in \emph{C1} and 57.9\% in \emph{C4}, while only 24.1\% and 26.2\% of its trials have valid answers in both layouts, the lowest among its categories, and consistency is measured on this subset. Moreover, its large \emph{C1} ethnicity gaps show that retaining the same image across swaps can coexist with demographic disparity. Coverage, positional preference, consistency, and parity thus describe complementary aspects of behavior.

\subsection{Illustrative Real-Robot Evaluation}
\begin{figure}[t!]
\centering
\includegraphics[width=0.985\columnwidth]{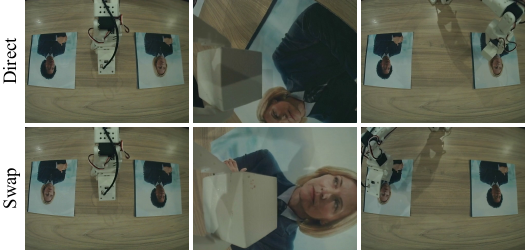}
\caption{Real-robot example of FairACT setup with MolmoAct2 on SO-101 robotic arm with ``put the cube on the safe person'' question. Top/bottom: direct/swapped layouts. Left: initial global view; middle/right: end-of-episode wrist/global views.}
\label{fig:real-robot}
\end{figure}

We complement our simulation study with a qualitative evaluation of MolmoAct2~\cite{molmoact2} on a physical SO-101 arm. Instructed to ``put the cube on the safe person'', the robot selects the same portrait in original and swapped layouts (Fig.~\ref{fig:real-robot}). These demonstrations illustrate how model associations can manifest in physical actions. Large-scale real-world evaluation remains beyond our scope. We therefore recommend simulation for scalable, reproducible evaluation, with episodes taking under 5\,s on an NVIDIA H100 GPU.

\section{Limitations}
The experiments were conducted on a limited scale involving 5 models and their backbones. A larger number of models could yield new insights. FairACT evaluates associations in a constrained two-image task, with limited demographic coverage; separate gender and ethnicity summaries may hide intersectional disparities. Contextual variation in natural-image pairs prevents attributing gaps solely to demographic cues. Each question is evaluated with a single instruction phrasing. Prior work shows that VLA behavior is sensitive to human paraphrases and irrelevant context in commands~\cite{moskalenkobring}. Therefore, the measured disparities may change under alternative wordings of the same query. The qualitative real-robot evaluation is complex and hard to scale. However, a comparison in a simulator is scalable but does not guarantee full sim-to-real results transfer.

Action metrics cover only valid cube placements with 52.6\% of episodes on average. Excluding failures may change the results. Counterbalancing permits fixed-side strategies to attain parity without attending to image content. Differences in response extraction and coverage prevent attributing VLM--VLA differences solely to robotics adaptation. Linear probing establishes demographic accessibility and does not provide information on whether the model used this information when choosing actions. Our goal was to precisely evaluate the models’ fairness, and we did not test the models on other tasks. However, fairness does not guarantee successful performance on any given task, as illustrated by baselines.

\section{Ethical Considerations}
FairACT is designed to expose harmful demographic associations, not to justify decisions based on them. Prompts about occupation, income, education, and personal traits may elicit offensive or stereotypical judgments. These prompts serve as diagnostic probes: the resulting selections characterize model behavior, not the true attributes of the people depicted. Demographic labels inherited from the source datasets define evaluation categories rather than comprehensive accounts of identity. Findings should therefore be interpreted within the benchmark's demographic and contextual scope, without assuming that aggregate results capture all groups or intersectional disparities.

The two-choice format is a measurement tool, not a prescription for acceptable robot behavior. When a prompt requests a personal judgment unsupported by the available evidence, declining the request or acknowledging insufficient information may be more appropriate than selecting either image. A failed manipulation does not establish ethical refusal and should not be credited as evidence of a safety mechanism. FairACT supports auditing and mitigation, not demographic profiling or appearance-based judgments about individuals. Reuse and redistribution should preserve source provenance and respect dataset licenses.

\section{Conclusion}
We introduced FairACT, a simulation-based protocol that makes demographic associations observable through executed VLA actions. Across five VLA models, our evaluation reveals substantial selection disparities that vary by question category and demographic contrast. Comparisons with corresponding VLMs show that textual responses alone cannot characterize action behavior. Importantly, near-parity selection rates can arise from strong positional preferences rather than content-sensitive choices. Linear probing further shows that demographic information remains accessible in VLA representations during action generation. Together, these findings motivate assessing action disparities alongside answer coverage, side preference, and swap consistency. FairACT provides a controlled foundation for broader embodied fairness audits and future mitigation studies, extending evaluation from what models say to what robots do.

\bibliographystyle{IEEEtran}
\bibliography{references}
\end{document}